\documentclass[11pt,a4paper]{article}
\usepackage[utf8]{inputenc}
\usepackage[T1]{fontenc}
\usepackage{amsmath,amssymb}
\usepackage{graphicx}
\usepackage{booktabs}
\usepackage{xcolor}
\usepackage{hyperref}
\usepackage{cite}
\usepackage{subfig}
\usepackage{bm}
\usepackage[margin=2.5cm]{geometry}

\hypersetup{colorlinks=false}

\begin{document}

\title{PSyncNet-2D: Parameter-Conditioned FNO Experts with Self-Attention
Fusion for Two-Dimensional Reservoir Flow Prediction}

\author{%
  \'{A}tila Ambr\'{o}sio Luna$^{1}$\thanks{Corresponding author: lacucaratila@aluno.puc-rio.br} \quad
  Mateus Martins de Lima$^{2}$ \quad
  Eduardo Gildin$^{2}$ \\
  Ulisses Braga-Neto$^{2}$ \quad
  Emilio Coutinho$^{3}$ \quad
  Daniel Carletti$^{3}$ \\
  Abelardo Borges Barreto~Jr.$^{1}$ \quad
  Sin\'{e}sio Pesco$^{1}$ \\[1.5ex]
  {\small $^{1}$Department of Applied Mathematics, Pontifical Catholic University of Rio de Janeiro (PUC-Rio),} \\
  {\small Rio de Janeiro, Brazil} \\
  {\small $^{2}$Department of Petroleum Engineering, Texas A\&M University, USA} \\
  {\small $^{3}$Petrobras, Brazil}
}

\date{}

\maketitle

\begin{abstract}
We present PSyncNet-2D, a modular surrogate framework for predicting
two-phase flow in two-dimensional reservoirs across multiple physical
parameters. It extends the Parameter-Melody/Expert-Attention paradigm from
one-dimensional scalar fields to full spatial grids. We train three Fourier Neural Operator (FNO2d) experts, each on a sweep of
one parameter: permeability ($K$), the water Corey exponent ($n_w$), or the
mobility ratio ($M\!=\!\mu_o/\mu_w$). A Transformer-based fusion network combines expert
predictions by treating each grid cell as a token, enabling global spatial
interactions across the reservoir. Each expert also receives a structural
well-geometry channel (WELL\_MAP) that encodes injector and producer locations
as a spatial prior. On 50~Latin hypercube sampling (LHS) test cases, including
26 cases with $n_w > 3$ (outside the training range), PSyncNet-2D achieves a
mean relative $L^2$ error of \textbf{0.41\%} on saturation fields and a median
$R^2$ of \textbf{0.918} for recovery-factor predictions. It reduces mean
$L^2$ error tenfold compared with the expert-mean baseline. The model also
generalizes to unseen Corey exponent values, indicating its ability to predict
beyond the single-parameter training distributions.
\end{abstract}


\section{Introduction}
\label{sec:intro}

Full-physics reservoir simulation is computationally prohibitive for real-time
decision-making, history matching, and uncertainty quantification, all of which
require thousands of forward simulations~\cite{chen2020reservoir}. Physics-informed
and data-driven surrogate models offer a promising alternative, trading controlled
approximation error for orders-of-magnitude speedups.

Early neural surrogates for reservoir simulation relied on CNNs and fully
connected networks~\cite{zhu2019physics}. These models often require retraining
for each parameter configuration and can struggle to capture the sharp saturation
fronts that arise in two-phase flow. Recurrent architectures partially address
temporal dependencies but lack spatial resolution. Fourier Neural Operators
(FNOs)~\cite{li2021fno,kovachki2023neural} overcome this limitation by learning
maps between function spaces in the frequency domain, with mesh-independent
inference and compact parameterizations.

In the subsurface domain, U-FNO~\cite{wen2022u} combined FNO layers with
U-Net skip connections to model multiphase CO$_2$ flow. Tang et al.~\cite{tang2022deep}
proposed a CNN-based surrogate for 3D data assimilation that requires training
across the full parameter space. Jo et al.~\cite{jo2024fno} applied
physics-informed neural operators to subsurface transport and demonstrated FNO
generalization to geological heterogeneity. To our knowledge, these studies do
not address \emph{out-of-distribution parameter combinations}: predicting the
joint effects of multiple varying physical parameters when training data cover
each parameter separately.

Physics-informed neural networks (PINNs)~\cite{raissi2019pinn} incorporate
governing equations into the loss function, but are costly to optimize and
difficult to scale to transient two-dimensional problems with sharp fronts. Mixture-of-experts architectures~\cite{jacobs1991adaptive} offer
a modular alternative by allowing specialized subnetworks to partition the
input space. Transformer encoders~\cite{vaswani2017attention,dosovitskiy2021vit}
provide global spatial context through self-attention, complementing the local
inductive bias of convolutional operators.

Our earlier PSyncNet work~\cite{luna2025psyncnet} introduced four modules
(Melody, Resonance, Momentum, and Harmony) for one-dimensional Buckley--Leverett
flow and achieved $R^2 \approx 0.97$. Its successor, PSyncNet-v2~\cite{luna2026psyncnetv2}, streamlined the architecture into two stages:
parameter-conditioned FNO experts and an attention-based fusion network. This
version reduced model complexity and improved accuracy, achieving an MSE of
approximately $6\!\times\!10^{-5}$. Both earlier works were limited to the
one-dimensional homogeneous case.

This letter makes four contributions:
\begin{enumerate}
  \item We extend Parameter-Melody/Expert-Attention to \emph{two-dimensional}
        ($11\times11$) spatial grids using FNO2d experts trained with
        multi-step rollouts.
  \item We introduce a \emph{structural prior channel} (WELL\_MAP) that encodes
        injector and producer locations in each expert's input.
  \item We develop a Transformer-based fusion module that treats the grid as a
        token sequence and enables \emph{global spatial interactions} through
        self-attention.
  \item We demonstrate generalization to 50 Latin hypercube sampling (LHS) test
        cases in which all three parameters vary simultaneously, including
        \emph{out-of-distribution} Corey exponents ($n_w\!>\!3$), although the
        NW expert is trained only on $n_w\in[1,3]$.
\end{enumerate}

\section{Problem Formulation}
\label{sec:problem}

\subsection{Two-Dimensional Two-Phase Flow}

We model two-phase oil--water flow on a 2D Cartesian grid of
$11\!\times\!11$ cells. The governing equations for the water and oil phases
are, respectively,
\begin{equation}
\begin{aligned}
  -\frac{1}{\mu_w}\nabla\cdot\!\left(k k_{rw}\,\nabla p\right)
  &+ \phi S_w c_{wr} \frac{\partial p}{\partial t}
   + \phi\frac{\partial S_w}{\partial t}
  = q_w''',\\[6pt]
  -\frac{1}{\mu_o}\nabla\cdot\!\left(k k_{ro}\,\nabla p\right)
  &+ \phi(1-S_w)c_{or}\frac{\partial p}{\partial t}
   - \phi\frac{\partial S_w}{\partial t}
  = q_o''',
\end{aligned}
  \label{eq:2phase}
\end{equation}
where $k$ is absolute permeability, $k_{rw}$ and $k_{ro}$ are the water- and
oil-phase relative permeabilities, $p$ is pressure, $\phi$ is porosity, $S_w$
is water saturation, and $\mu_w$ and $\mu_o$ are the water and oil viscosities.
The coefficients $c_{wr}$ and $c_{or}$ denote the compressibility terms in the
water- and oil-phase equations, respectively; $q_w'''$ and $q_o'''$ are the
corresponding volumetric source/sink terms.

Corey-type relative permeabilities
\cite{corey1954interrelation} are used:
\begin{equation}
  k_{rw}(S_w) = k_{rw}^{0}\,S_w^{N_w}, \quad
  k_{ro}(S_w) = k_{ro}^{0}\,(1-S_w)^{N_o},
  \label{eq:corey}
\end{equation}
where $N_w\equiv n_w$ is the water Corey exponent and $N_o$ is the
oil-phase Corey exponent. Well source terms are modeled using the Peaceman well model~\cite{peaceman1983interpretation}, which couples each grid block to a point
source or sink through a steady-state transmissibility factor.

\subsection{Reservoir Configuration and Dataset}

The domain is a unit square discretized into $11\!\times\!11$ grid blocks.
Four injector wells are placed at the corners and one producer at the center
$(5,5)$, encoding a standard five-spot flooding pattern. Reservoir properties
vary across three scalar parameters:
$K \in [100,\,250]$\,mD (absolute permeability, PERMI),
$n_w \in [1,\,3]$ (water Corey exponent, NW), and
$M = \mu_o/\mu_w \in [1,\,5]$ (mobility ratio, where $\mu_o{=}1.0$\,cP is fixed
and $\mu_w \in [0.2,\,1.0]$\,cP varies).

\begin{figure}[htbp]
  \centering
  \includegraphics[width=0.8\linewidth]{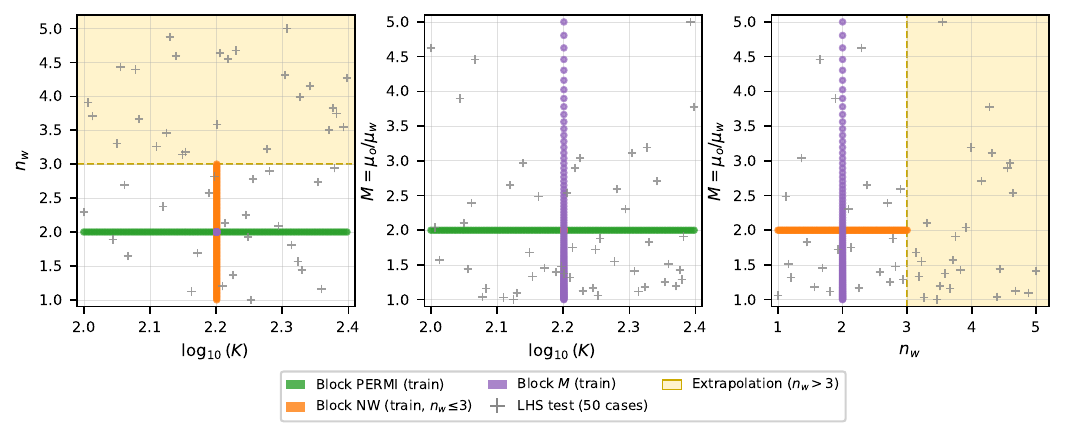}
  \caption{Parameter space: training blocks (colored) and LHS test cases
           (gray crosses, $n{=}50$). Each panel shows a 2D projection.
           The shaded region marks $n_w\!>\!3$, beyond the NW training range.
           The LHS design samples the full $K$--$n_w$--$M$ cube including
           the extrapolation zone.}
  \label{fig:param_space}
\end{figure}

The dataset comprises \textbf{300 single-parameter simulations}, divided into
three orthogonal blocks of 100 cases. In each block, one parameter varies while
the other two are held fixed at their reference values ($K_0{=}158.85$\,mD,
$n_{w,0}{=}2$, and $M_0{=}2$). An additional \textbf{50 Latin hypercube
sampling (LHS) test cases} (IDs~304--353) vary all three parameters
simultaneously and provide a space-filling test design. The test set includes
values of $n_w$ up to \textbf{5.0}, beyond the NW expert's training range
$[1,3]$. Of the 50 test cases, 24 are in range ($n_w\!\leq\!3$) and 26 are
extrapolative ($n_w\!>\!3$). Figure~\ref{fig:param_space} shows the training
blocks and LHS test cases, including the extrapolation region.

\subsection{Parameter Correlation Analysis}

To motivate the expert-per-parameter design, we performed a Pearson correlation
analysis between the three input parameters and three saturation-field metrics:
\textit{slope} (mean $\partial_t S_w$, proxy for front velocity),
\textit{peak\_std} (spatial standard deviation, proxy for front shape), and
\textit{grad\_cc} (corner-to-center saturation difference, proxy for geometry).
Key findings:
\begin{itemize}
  \item $K$ is the dominant driver of front velocity ($r\!=\!0.92$, $p<0.05$),
        with an approximately linear relationship.
  \item $n_w$ and $M$ primarily control front shape and geometry
        ($r\!\approx\!0.45$--$0.54$ with peak\_std and grad\_cc).
  \item The two shape metrics are highly correlated with each other ($r\!=\!0.96$),
        confirming that they capture complementary aspects of the same spatial dynamics.
  \item A linear model with pairwise interaction terms achieves $R^2{>}0.94$ for
        all three metrics, yet interaction terms are statistically significant,
        justifying a non-linear fusion stage.
\end{itemize}

\begin{figure}[htbp]
  \centering
  \includegraphics[width=0.6\linewidth]{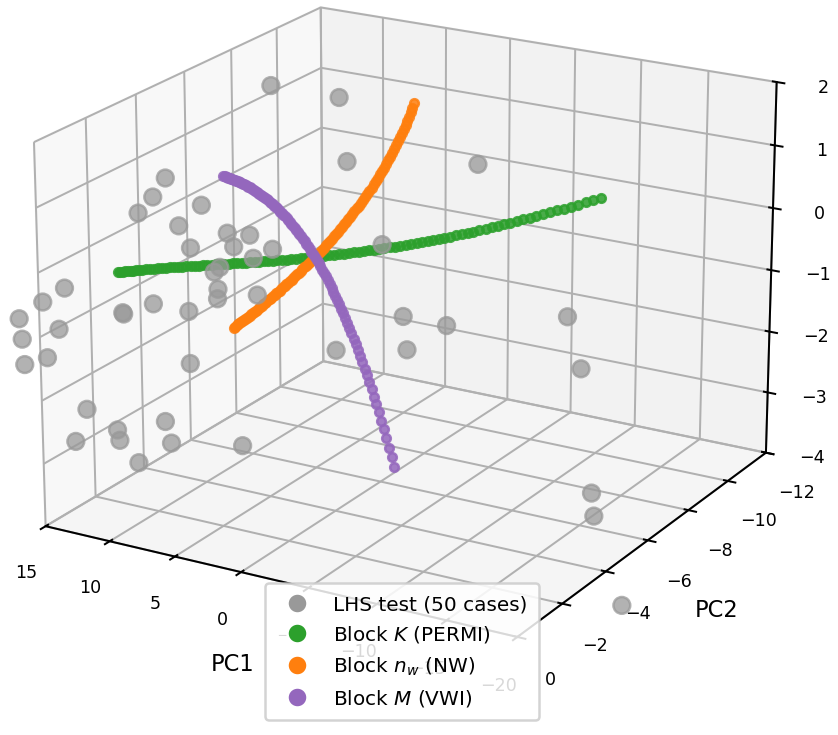}
  \caption{3D PCA of final-timestep saturation fields (PC1+PC2+PC3\,=\,99.5\%),
           fitted on the 50 LHS test cases (gray). The 300 training simulations
           are projected onto this basis and colored by block: Block~$K$
           (green), Block~$n_w$ (orange), Block~$M$ (purple).}
  \label{fig:pca}
\end{figure}

A principal component analysis (PCA) of final-timestep saturation fields,
fitted to the 50 LHS test cases, shows that the first three components explain
\textbf{99.5\%} of the variance (PC1: 91.9\%, PC2: 6.1\%, and PC3: 1.5\%).
When projected onto this basis, the three single-parameter training blocks
spread along distinct, nearly orthogonal directions, forming a characteristic
star-shaped pattern. The LHS test cases lie within this pattern, suggesting
that the training blocks span the relevant latent space. This structure
supports the one-expert-per-parameter design: $K$, $n_w$, and $M$ appear to
drive saturation dynamics along largely independent directions.
Figure~\ref{fig:pca} shows the projected training blocks and test cases.

\section{Methodology}
\label{sec:method}

Training proceeds in two stages: (i)~independent expert training and
(ii)~fusion training with frozen experts.

\subsection{WELL\_MAP Structural Prior}

A static well-geometry channel $\mathbf{W} \in \mathbb{R}^{11\times11}$ encodes
well locations: $+1$ at the four injector corners, $-1$ at the central
producer, and $0$ elsewhere. This channel is concatenated to every expert
input, providing a spatially consistent structural prior without any additional
learnable parameters.

\subsection{Parameter-Melody Experts (Stage~1)}

Each parameter $p \in \{K,\,n_w,\,M\}$ has a
dedicated FNO2d expert $\mathcal{M}_p$. The input to expert $p$ at time $t$ is
\begin{equation}
  \mathbf{x}^{(p)}_t =
    \bigl[S_t;\;\lambda_p\cdot\mathbf{1}_{11\times11};\;\mathbf{W}\bigr]
    \in \mathbb{R}^{3\times11\times11},
  \label{eq:expert_input}
\end{equation}
where $S_t \in [0,1]^{11\times11}$ is the current saturation field and
$\lambda_p$ the normalized parameter value. The expert predicts
$\hat{S}_{t+1} = \mathcal{M}_p(\mathbf{x}^{(p)}_t)$.

Each FNO2d block~\cite{li2021fno,kovachki2023neural} applies a spectral
convolution in the Fourier domain and a residual pointwise convolution:
\begin{equation}
  v_{l+1}(\mathbf{x}) =
    \sigma\!\left(W_l\,v_l(\mathbf{x}) +
    \mathcal{F}^{-1}\!\left[R_l \cdot \mathcal{F}[v_l]\right]\!(\mathbf{x})\right),
  \label{eq:fno_layer}
\end{equation}
where $R_l$ is a learnable complex tensor truncated to four Fourier
modes per spatial dimension, $W_l$ is a pointwise linear map, and $\sigma$
denotes the GELU activation. Three Fourier layers are stacked, with channel
width $C\!=\!32$.

We train the experts using a \emph{multi-step rollout loss}:
\begin{equation}
  \mathcal{L}_{\text{melody}} =
    \frac{1}{T_r}\sum_{k=1}^{T_r}
    \bigl\|\hat{S}_{t+k} - S_{t+k}\bigr\|_2^2,
  \label{eq:rollout_loss}
\end{equation}
with $T_r\!=\!20$ rollout steps. Using multiple rollout steps constrains the
autoregressive dynamics and helps limit error accumulation during long rollouts.
We train the experts independently and freeze them before Stage~2.

\subsection{ExpertAttentionFusion2D (Stage~2)}

The fusion network $\mathcal{F}_\theta$ treats the $11\!\times\!11$ grid as
a sequence of $N\!=\!121$ tokens and applies a Transformer encoder to enable
global spatial interactions between all cells simultaneously.

Each cell $j$ is represented by a 7-dimensional feature vector:
\begin{equation}
  \mathbf{f}_j = \bigl[S_t(j),\,\lambda_K(j),\,\lambda_{n_w}(j),
  \,\lambda_M(j),\,e^{(K)}_t(j),
  \,e^{(n_w)}_t(j),\,e^{(M)}_t(j)\bigr],
  \label{eq:token}
\end{equation}
concatenating the current saturation, three normalized parameters, and the
three expert predictions at that cell. Tokens are projected to dimension
$D\!=\!32$ and summed with learned positional embeddings:
\begin{equation}
  \mathbf{z}_j = \mathbf{W}_\text{in}\,\mathbf{f}_j + \mathbf{p}_j,
  \quad \mathbf{p}_j \in \mathbb{R}^D.
  \label{eq:token_proj}
\end{equation}

Two Transformer encoder layers with $H\!=\!4$ self-attention heads
($D_h\!=\!8$) and feed-forward dimension $4D$ process the full sequence
$\{\mathbf{z}_j\}_{j=1}^{121}$:
\begin{equation}
  \{\mathbf{h}_j\} = \text{TransformerEncoder}\bigl(\{\mathbf{z}_j\}\bigr).
  \label{eq:transformer}
\end{equation}
The predicted saturation at each cell is obtained via a shared linear head:
\begin{equation}
  \hat{S}_{t+1}(j) = \mathbf{W}_\text{out}\,\mathbf{h}_j \in \mathbb{R}.
  \label{eq:output_proj}
\end{equation}

Self-attention across all 121 tokens allows the model to capture long-range
spatial interactions, such as the coupling between corner injectors and the
central producer, without inductive bias from local convolutions.
The total parameter count of the fusion network is approximately 60\,K.

We train the fusion network on the combined 300-simulation dataset using
single-step MSE and early stopping based on a held-out validation split
(patience~$=20$).

\section{Experiments and Results}
\label{sec:results}

\subsection{Training Details}

We implemented all models in PyTorch and trained them on a single NVIDIA GPU.
For the experts, we used the Adam optimizer with a learning rate of $10^{-3}$,
a batch size of 32, and $T_r\!=\!20$ rollout steps. For the fusion network,
we used Adam with a learning rate of $10^{-3}$ and a batch size of 256. We
normalized all parameters to $[0,1]$ before training.

\subsection{Expert Performance}

All experts achieve a single-step test MSE below $6\!\times\!10^{-6}$,
indicating that the FNO2d models with rollout training accurately capture
saturation dynamics within each parameter family.

\begin{figure}[htbp]
  \centering
  \includegraphics[width=0.8\linewidth]{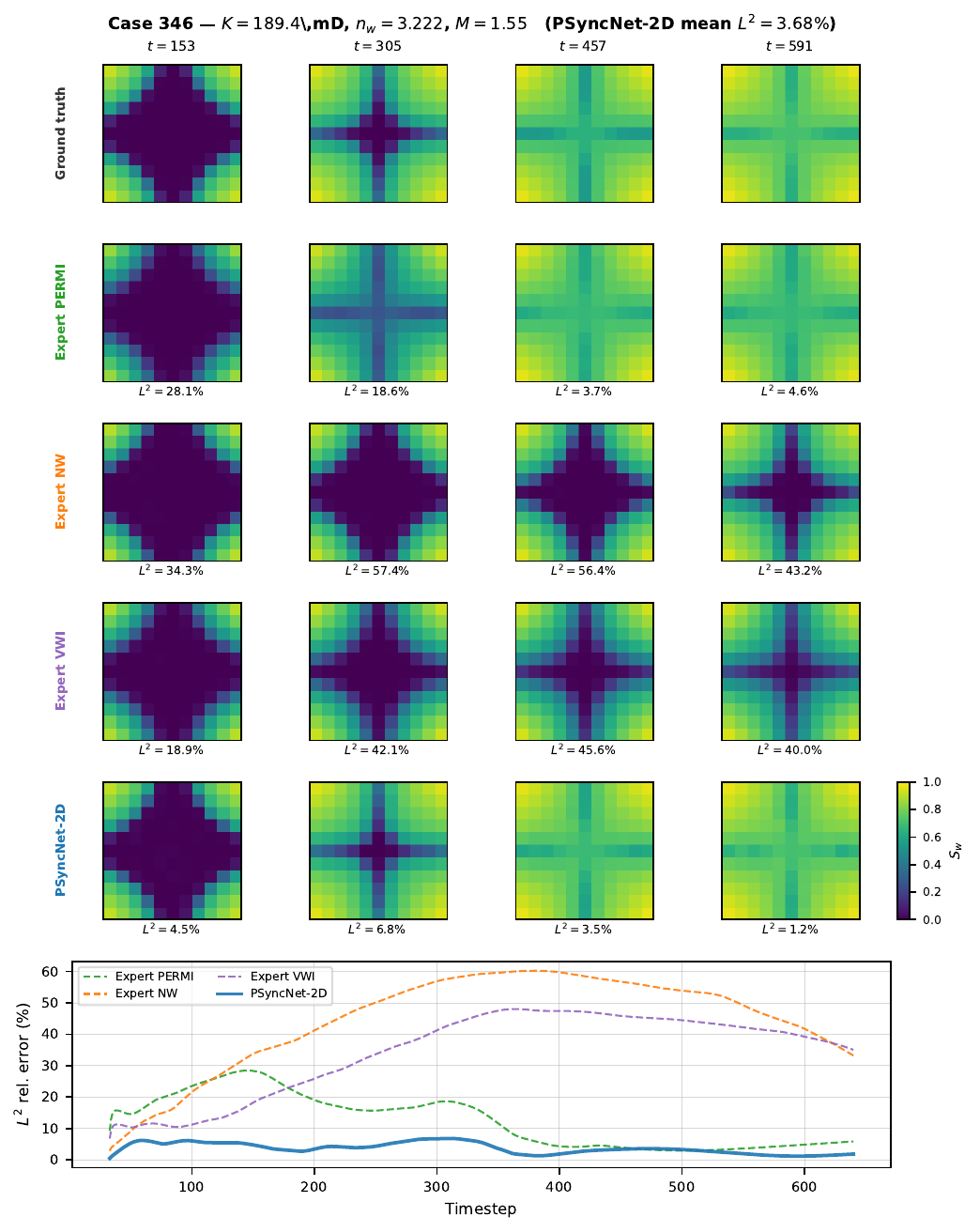}
  \caption{Autoregressive rollout comparison for one LHS test case. The rows
           show the three single-parameter experts and PSyncNet-2D. The columns
           show saturation fields at four timesteps and their per-snapshot
           relative $L^2$ errors (\%). The bottom panel shows relative $L^2$
           error over the full rollout. PSyncNet-2D ($L^2{=}0.27\%$)
           outperforms each individual expert despite the out-of-distribution
           value of $n_w$.}
  \label{fig:expert_rollout}
\end{figure}

Figure~\ref{fig:expert_rollout} compares rollouts from all three experts and
PSyncNet-2D for LHS test case~346 ($K{=}189.4$\,mD, $n_w{=}3.22$,
$M{=}1.55$), which is outside the NW training range. The individual experts
accumulate relative $L^2$ errors of 5--20\%, whereas PSyncNet-2D maintains an
error below 1\% throughout the rollout despite the out-of-distribution Corey
exponent.


\subsection{Fusion Generalization on LHS Test Cases}


PSyncNet-2D reduces mean $L^2$ error by a factor of $10$ compared with the
expert-mean baseline across all test cases and by a factor of $9$ on the
extrapolation subset. This result suggests that the fusion network can
compensate for the NW expert's out-of-distribution behavior by leveraging
complementary information from the other experts. PSyncNet-2D has lower $L^2$
error than the expert mean in all 50 test cases.

\subsection{Corey Exponent Extrapolation}

We evaluated generalization beyond the NW expert's training range, $[1,3]$,
using 26 LHS cases with $n_w\in(3,5]$. Although the NW expert was trained only
for $n_w\leq3$ and its errors increase on these cases, the fusion network also
uses predictions from the PERMI and $M$ experts. Consequently, it reduces mean
relative $L^2$ error from $5.35\%$ for the expert-mean baseline to $0.59\%$,
a ninefold improvement. This result suggests that fusion can partly compensate
for an individual expert's extrapolation error by leveraging complementary
information from the other experts.

\subsection{Recovery Factor Prediction}

\begin{figure}[htbp]
  \centering
  \includegraphics[width=0.8\linewidth]{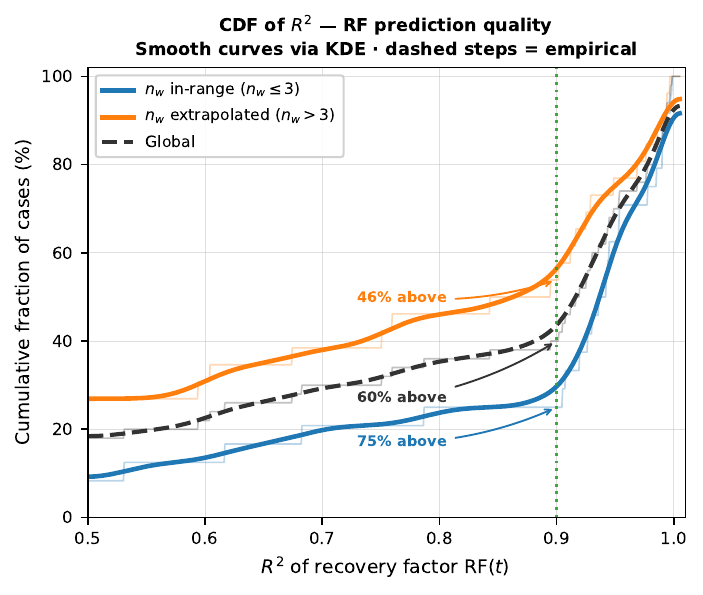}
  \caption{Cumulative distribution of recovery factor $R^2$ across 50 LHS
           test cases. Smooth curves use a Gaussian filter; faint step curves
           show the empirical CDF. In-range cases ($n_w\!\leq\!3$, blue) achieve
           higher $R^2$ than extrapolated cases ($n_w\!>\!3$, orange). The
           vertical line marks $R^2{=}0.9$; percentages indicate the fraction
           of cases above this threshold.}
  \label{fig:rf_cdf}
\end{figure}

Figure~\ref{fig:rf_cdf} shows the cumulative distribution of recovery-factor
prediction $R^2$ across the 50 LHS test cases. We derive recovery factor from
the autoregressive saturation rollout as the fraction of oil displaced over
time. Overall, 60\% of cases achieve $R^2\geq0.9$ (median $R^2=0.918$).
Among in-range cases ($n_w\leq3$), 75\% achieve $R^2\geq0.9$ (median $0.939$).
Among extrapolated cases, 46\% still achieve $R^2\geq0.9$ (median $0.869$),
indicating a degradation in performance rather than a complete failure beyond
the training range.

\subsection{Computational Efficiency}

Once trained, PSyncNet-2D performs a full 600-step autoregressive rollout in
under \textbf{0.5\,s} on a single GPU. The three FNO2d experts share the same
architecture (approximately 45,000 parameters each) and can be evaluated in
parallel. The Transformer fusion adds approximately 60,000 parameters.

The modular training strategy (experts first, fusion second) also reduces
data requirements: each expert sees only $100$ single-parameter simulations,
and the fusion trains on their frozen outputs from all $300$ simulations.
This staged design avoids optimizing all parameters jointly, which would
require significantly more data and compute to prevent mode collapse across
parameter blocks. The total footprint of
PSyncNet-2D has approximately \textbf{195,000 parameters}, substantially fewer than
comparable 2D reservoir surrogates based on U-Net or encoder--decoder
CNNs~\cite{tang2022deep,wen2022u}.

\subsection{Attention Weight Interpretation}

The Transformer encoder computes self-attention across all 121 spatial tokens.
Inspection of the learned attention patterns on the LHS test cases indicates
that cells near the central producer receive greater aggregate attention from
surrounding injector cells. This pattern is consistent with the five-spot
geometry encoded by WELL\_MAP. Cells near the flood front (where saturation
gradients are nonzero) also attract stronger cross-cell attention than cells
in already-flooded or dry regions, consistent with the role of long-range
pressure coupling in front dynamics.

\subsection{Ablation Study: PSyncNet-2D vs.\ the Linear Surrogate}

To assess the value of the nonlinear expert-attention architecture, we compare
PSyncNet-2D against a global linear surrogate fitted on the same 300 training
simulations. The linear model predicts the saturation field at each timestep
directly from the three normalized parameters:
\begin{equation}
  \hat{S}(\mathbf{x},t;\,\boldsymbol{\lambda}) =
    \alpha(\mathbf{x},t) +
    \beta_K(\mathbf{x},t)\,\lambda_K +
    \beta_{n_w}(\mathbf{x},t)\,\lambda_{n_w} +
    \beta_M(\mathbf{x},t)\,\lambda_M,
  \label{eq:linear}
\end{equation}
where $\boldsymbol{\lambda} = (\lambda_K, \lambda_{n_w}, \lambda_M)$ are the
normalized inputs and the coefficients are fitted independently per cell and
timestep via ridge regression~\cite{hoerl1970ridge}.

\begin{figure}[htbp]
  \centering
  \includegraphics[width=0.8\linewidth]{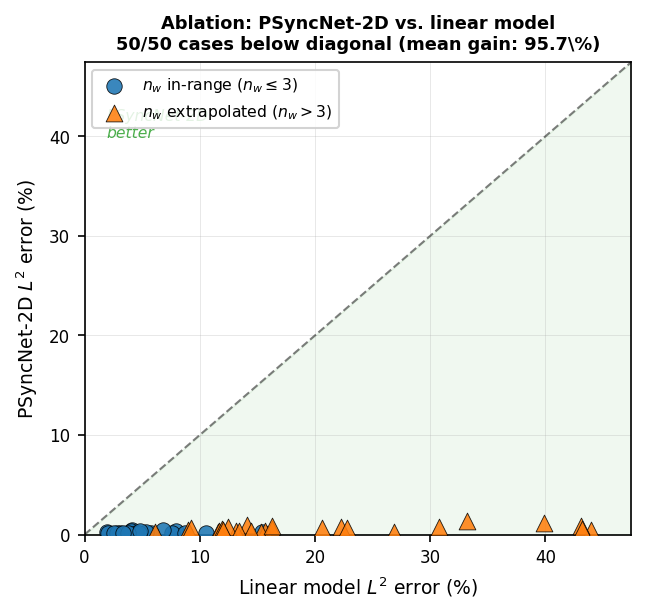}
  \caption{Ablation study comparing PSyncNet-2D and the linear surrogate by
           relative $L^2$ error across the 50 LHS test cases. Points below the diagonal indicate
           PSyncNet-2D is more accurate. Circles:
           $n_w\!\leq\!3$ (in-range); triangles: $n_w\!>\!3$ (extrapolated).}
  \label{fig:ablation}
\end{figure}

Figure~\ref{fig:ablation} compares the per-case relative $L^2$ errors of the
two methods across the 50 LHS test cases. The linear surrogate has a mean error
of $13.1\%$, whereas PSyncNet-2D has a mean error of $0.41\%$, a 32-fold
reduction. PSyncNet-2D outperforms the linear model in all 50 cases, with a
mean error reduction of $95.7\%$. This advantage also holds for extrapolated
cases ($n_w\!>\!3$, shown as triangles), for which the linear model performs
worse because it cannot capture the nonlinear effects of the Corey exponent on
the saturation front. These results support the value of combining nonlinear
spectral convolutions with attention-based fusion.

\section{Conclusion}
\label{sec:conclusion}

We presented PSyncNet-2D, a modular surrogate for two-dimensional, two-phase
reservoir flow. Its design combines independently trained FNO experts, a
WELL\_MAP structural prior, and Transformer-based fusion, with grid cells
represented as tokens. This architecture generalizes to multi-parameter
combinations not seen during training, despite the experts being trained on
single-parameter sweeps.

Across 50 LHS test cases, including 26 with $n_w\!>\!3$ (outside the training
range), PSyncNet-2D achieves a mean relative $L^2$ error of
$\mathbf{0.41\%}$ and a median recovery-factor $R^2$ of $\mathbf{0.918}$. It
reduces mean $L^2$ error tenfold compared with the expert-mean baseline and
outperforms that baseline in all 50 cases. The linear-surrogate comparison
shows a 32-fold reduction in mean error. PCA of the final saturation fields
shows that the three parameter blocks occupy largely distinct directions in
the leading-component space, supporting the one-expert-per-parameter design.
With approximately 195,000 parameters and a reported 300-fold inference
speedup over the numerical simulator, PSyncNet-2D offers a compact surrogate
for multi-parameter reservoir-flow prediction.

Future work will explore (i)~joint fine-tuning of experts and fusion,
(ii)~extension to spatially heterogeneous permeability and channel-flow
geometries, (iii)~integration of physical constraints in the fusion loss,
and (iv)~validation against higher-fidelity commercial simulators for
field-scale applications.

\bibliographystyle{unsrt}
\bibliography{references}

\end{document}